\documentclass[letterpaper]{article} % DO NOT CHANGE THIS
\usepackage{aaai2027}  % DO NOT CHANGE THIS
\usepackage[hyphens]{url}  % DO NOT CHANGE THIS
\usepackage{graphicx} % DO NOT CHANGE THIS
\usepackage{natbib}  % DO NOT CHANGE THIS AND DO NOT ADD ANY OPTIONS TO IT
\usepackage{caption} % DO NOT CHANGE THIS AND DO NOT ADD ANY OPTIONS TO IT
\usepackage{algorithm}
\usepackage{algorithmic}

\usepackage{newfloat}
\usepackage{listings}
\DeclareCaptionStyle{ruled}{labelfont=normalfont,labelsep=colon,strut=off} % DO NOT CHANGE THIS
\floatstyle{ruled}
\newfloat{listing}{tb}{lst}{}
\floatname{listing}{Listing}

\usepackage{booktabs}

\title{FlowWarp: Manifold-Motivated Optical Flow Augmentation for Visual Recognition}
\author{
    Xinru Liang
}
\affiliations{
    College of AI\\
    Tsinghua University\\
    liangxr25@mails.tsinghua.edu.cn
}

\usepackage{amsmath, amssymb, bm, multirow}

\nocopyright
\begin{document}

\maketitle

\begin{abstract}
Structure-sensitive visual recognition requires augmentation that increases diversity without corrupting anatomy, object boundaries, or label geometry. Current pipelines mainly perturb intensities, patches, or handcrafted grids, leaving data-driven non-rigid deformation insufficiently controlled in low-data 3D medical settings. We introduce \textbf{FlowWarp}, a correspondence-guided framework that uses dense optical flow as a deformation prior rather than a source of image or label mixing. FlowWarp filters unreliable correspondences with cycle consistency, smooths and normalizes the field, samples bounded deformation strength from a Beta controller, and constructs a pseudo-3D prior with cross-slice regularization for volumes. Across 575 medical 3D cases and 172,577 medical 2D images, the strongest settings reach 81.03\% average Dice on BraTS-Ped, 80.05\% on BraTS-Met, 90.91\% on ISLES, 0.834 AUC and 97.8\% accuracy on ChestX-ray14, 89.8\% accuracy on EyePACS, and 86.5\% balanced accuracy on ISIC 2019. Raw-flow comparisons and controller ablations support the conclusion that correspondence quality and moderate deformation control are complementary within the evaluated scope.
\end{abstract}

\section{Introduction}

Structure-sensitive recognition is a natural testbed for augmentation because it requires diversity, label compatibility, and geometric fidelity at the same time. In medical segmentation and disease classification, labeled data are scarce, and even small boundary changes can alter the supervision signal. Unrealistic structures or ambiguous labels can therefore weaken calibration, topology preservation, and downstream reliability, especially when lesions are small or boundaries are already hard to localize.

Data augmentation is the standard response, but common strategies still operate directly in pixel space. Flipping, rotation, scaling, and intensity jittering mainly model rigid transformations or global appearance changes. Elastic deformations and B-spline grids~\cite{simard2003best, cirillo2021what} add spatial perturbations, but usually sample fields from handcrafted distributions. Learned policies such as RandAugment~\cite{cubuk2020randaugment} and AugMix~\cite{hendrycks2019augmix} optimize basic operations instead of providing a data-driven geometric primitive. Prior deformation-based augmentation has moved in that direction by learning class-dependent diffeomorphisms, registration-driven transforms, or volumetric deformation models~\cite{hauberg2016dreaming,zhao2019data,he2024statistical}. This gap is sharper for volumetric data, where naive slice-wise augmentation can create unrealistic inter-slice discontinuities.

Under the manifold view, useful augmentation should move samples along locally plausible directions rather than through arbitrary interpolation. MixUp~\cite{mixup} and CutMix~\cite{cutmix} are effective image-level regularizers, but pixel interpolation or composition can blur boundaries, distort small regions, and create label ambiguity when annotations remain spatially aligned~\cite{zeta-mixup,carvemix,CARMix,roam,GFCS}. Learning-based generation offers diversity, but it can be expensive and difficult to stabilize in low-data 3D settings. As a result, current pipelines still lack a lightweight mechanism that transfers plausible deformation patterns without simultaneously transferring pixel content or labels.

\begin{figure*}[t]
\centering
\includegraphics[width=\textwidth]{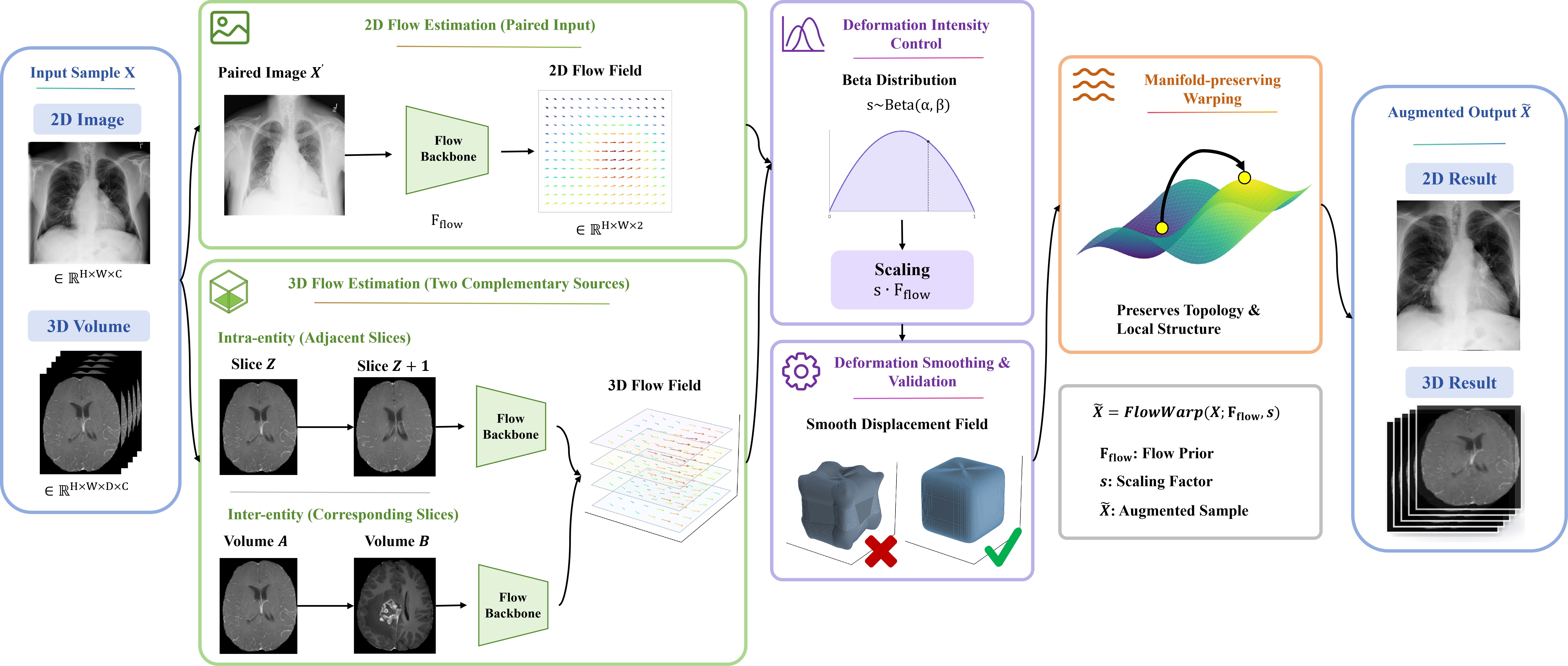} 
\caption{FlowWarp estimates a dense deformation prior from paired data, converts raw correspondence into a controlled displacement field through reliability weighting, filtering, smoothing, and bounded magnitude control, and applies it as a label-compatible warp. Paired samples contribute deformation cues only, not intensities or labels.}
\label{fig:1}
\end{figure*}

We address this gap with \textbf{FlowWarp}, a correspondence-guided augmentation framework built on one principle. Paired samples should contribute deformation cues, not mixed intensities or labels. FlowWarp uses dense correspondence as a local geometric probe, filters unreliable vectors, and turns the result into a bounded stochastic warp. Optical flow is suitable here because it provides dense local displacement from paired observations and can be imported from strong off-the-shelf estimators. For 3D data, we combine slice-wise correspondence with cross-slice regularization, enabling conservative volumetric deformation without a full 3D flow estimator.

Our main contributions are:
\begin{itemize}
    \item \textbf{A geometry-aware augmentation framework.} We propose FlowWarp, which uses dense correspondence as a deformation prior instead of a source of intensity or label mixing for structure-sensitive recognition.
    \item \textbf{A unified design for 2D and 3D data.} We develop a controlled warping pipeline with reliability filtering, bounded magnitude control, and label-consistent resampling, and extend it to volumes through pseudo-3D prior construction and cross-slice regularization.
    \item \textbf{Extensive empirical validation.} We evaluate FlowWarp on three 3D segmentation datasets, three 2D classification datasets, and an ImageNet-1K case study, where it consistently improves over conventional augmentation, mixing-based baselines, and raw-flow warping.
\end{itemize}

\section{Related Works}
\subsection{Data Augmentation for Medical Image Analysis}

Medical image analysis depends heavily on augmentation because labels are scarce and structure must remain reliable. Traditional transforms such as flipping, rotation, scaling, elastic deformation, and intensity perturbation are effective but largely handcrafted~\cite{simard2003best,cirillo2021what}. Learning-based augmentation extends this line through interpolation, registration-driven deformation, and deformation modeling. Hauberg et al.~\cite{hauberg2016dreaming} learn class-dependent diffeomorphisms, Zhao et al.~\cite{zhao2019data} use learned registration transforms, He et al.~\cite{he2024statistical} build a statistical deformation model, and later work studies tuned deformation policies or cross-subject registration-based augmentation~\cite{xiao2024data,shin2026csra}. VoxelMorph and SynthMorph are also relevant because they provide reusable deformation estimators and sampling pipelines~\cite{balakrishnan2019voxelmorph,hoffmann2022synthmorph}. Policy-based methods such as RandAugment and AugMix improve robustness~\cite{cubuk2020randaugment,hendrycks2019augmix}, but they still rely on predefined operators. FlowWarp instead uses paired correspondence cues to build a bounded deformation prior without optimizing for alignment quality or fitting a separate deformation distribution.

\subsection{Mixing-based Augmentation Methods}

Mixing-based augmentation synthesizes samples through interpolation or patch replacement~\cite{mixup,cutmix}, with later variants such as TransMix and MergeMix refining labels or feature interactions~\cite{transmix,mergemix}. Generative augmentation further expands diversity through diffusion or semantic editing~\cite{dunlap2023diversify,trabucco2024effective,diffusemix}. In medical imaging, CarveMix, CARMix, style-based mixup, MRGen, and recent flow-matching augmentation adapt synthesis to lesion, modality, or subclass structure~\cite{carvemix,CARMix,SMEDL,mrgen2025,nutzel2026flow}. These methods are effective for diversity, but they usually modify appearance, local texture statistics, or soft labels together. FlowWarp instead focuses on coordinate-domain deformation for supervision tied to precise spatial layout.

\subsection{Optical Flow and Geometry-aware Image Transformation}

Optical flow and dense correspondence describe motion in the coordinate domain. Farneb\"ack, RAFT, GMA, RoMa, CorrMLP, CARL, FlowReg, and Bayesian anatomical-disentanglement methods show that correspondence estimators can encode strong structural priors~\cite{roma2024,corrmlp2024,carl2025,fu2026flowreg,luo2026bayesian}. Their primary goal, however, is still matching, alignment, or deformation modeling itself. Optical flow is attractive for augmentation because it provides dense local displacement without changing intensity statistics, but raw-flow warping remains noisy when used directly. FlowWarp therefore converts correspondence into a controlled deformation prior through reliability filtering and bounded regulation before warping.

\begin{figure}[ht]
\centering
\includegraphics[width=\columnwidth]{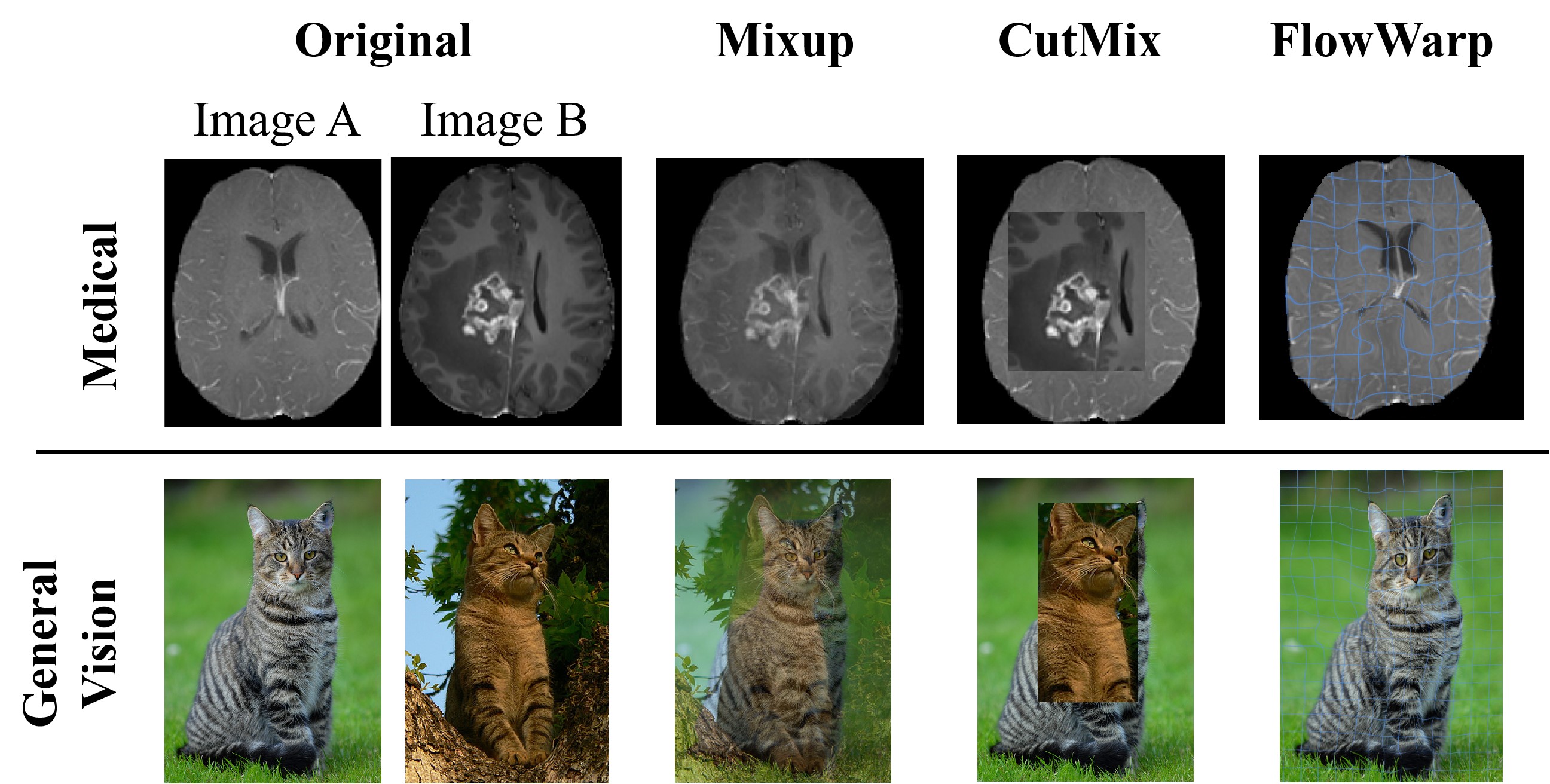}
\caption{Qualitative comparison visualization (Original / MixUp / CutMix / FlowWarp) on medical \& general images. We show MixUp and CutMix as representative pixel-space mixing baselines. TransMix~\cite{transmix} follows the same CutMix-style composition, while MergeMix~\cite{mergemix} mainly changes higher-level feature interactions.}
\label{fig:2}
\end{figure}

\providecommand{\FlowWarp}{\textsc{FlowWarp}}
\providecommand{\BetaDist}{\mathrm{Beta}}

\section{Method}
\label{sec:method}

\subsection{Theoretical Motivation and Problem Definition}
\label{sec:method-theory}

Under the manifold hypothesis, valid images concentrate near a low-dimensional structure in pixel space~\cite{tenenbaum2000global,roweis2000lle}. Augmentation should therefore change local geometry enough to improve invariance, but not so much that semantic identity, topology, or spatial supervision becomes inconsistent.

Optical flow estimates dense correspondence under local constancy and spatial coherence assumptions~\cite{horn1981determining,lucas1981iterative,brox2004high}. Flow-based warping reparameterizes coordinates according to estimated motion, consistent with self-supervised flow, view synthesis, and interpolation literature~\cite{yu2016back,guizilini2022learning,jin2023unified,kong2022ifrnet,priessner2024cafi}. This makes optical flow a natural source of deformation cues when augmentation must preserve label geometry and local structure. The remaining challenge is control. Raw flow must be filtered, normalized, and bounded before use as augmentation.

\subsection{Formulation and Overview}
\label{sec:method-overview}

FlowWarp uses dense correspondence as a deformation prior. The paired sample contributes motion cues, while its intensities and labels remain untouched. The objective is augmentation, not target alignment. We therefore convert correspondence into a regularized stochastic field whose role is to perturb geometry while preserving supervision compatibility.

Let $\mathbf{x}\in\mathbb{R}^{H\times W\times C}$ denote a 2D image and $\mathbf{x}\in\mathbb{R}^{H\times W\times D\times C}$ denote a 3D volume. Given an input sample $\mathbf{x}$ and a paired view $\mathbf{x}'=P(\mathbf{x})$, FlowWarp estimates a displacement prior, converts it into a controlled field $\mathbf{u}_s$, and warps the input by
\begin{equation}
\tilde{\mathbf{x}}=\mathbf{x}\circ\phi_s,\qquad
\phi_s(\mathbf{p})=\mathbf{p}+\mathbf{u}_s(\mathbf{p}),
\label{eq:flowwarp_overview}
\end{equation}
where $\mathbf{p}$ indexes spatial coordinates. For classification, the class label remains unchanged; for segmentation, the same coordinate map is applied to both image and annotation. Throughout, $P(\mathbf{x})$ is used purely for geometry, with no transferred intensities or labels.

% \begin{algorithm}[t]
% \caption{FlowWarp Augmentation}
% \label{alg:flowwarp}
% \begin{algorithmic}[1]
% \REQUIRE Training sample $(\mathbf{x},\mathbf{y})$, flow model $G_\psi$, pairing operator $P$, bounded scale sampler $\mathcal{D}_s$, maximum displacement $d_{\max}$, warp multiplier $m$, cycle threshold $\tau$
% \ENSURE Augmented sample $(\tilde{\mathbf{x}},\tilde{\mathbf{y}})$
% \STATE $\mathbf{x}' \leftarrow P(\mathbf{x})$
% \IF{$\mathbf{x}$ is a 3D volume}
%     \STATE Build a pseudo-3D prior from Eqs.~\eqref{eq:intra_flow}--\eqref{eq:inter_flow}
% \ELSE
%     \STATE Estimate $\mathbf{u}\leftarrow G_\psi(\mathbf{x},\mathbf{x}')$
% \ENDIF
% \STATE Compute reliability weights and filtered flow using Eqs.~\eqref{eq:cycle_residual}--\eqref{eq:cycle_mask}
% \STATE Normalize $\hat{\mathbf{u}}$ using Eq.~\eqref{eq:robust_norm}
% \STATE Sample a bounded scale coefficient $s\sim\mathcal{D}_s$
% \STATE Compute $\mathbf{u}_s$ using Eq.~\eqref{eq:beta_control_revised}
% \STATE $\phi_s(\mathbf{p})\leftarrow \mathbf{p}+\mathbf{u}_s(\mathbf{p})$
% \STATE $\tilde{\mathbf{x}}\leftarrow \mathbf{x}\circ\phi_s$
% \STATE $\tilde{\mathbf{y}}\leftarrow \mathbf{y}\circ\phi_s$ for segmentation; keep the class label for classification
% \RETURN $(\tilde{\mathbf{x}},\tilde{\mathbf{y}})$
% \end{algorithmic}
% \end{algorithm}

\begin{table*}[ht]
\centering
\caption{3D medical segmentation results (Dice, \%). \textbf{Bold}: best. \underline{Underline}: second best. ET: enhancing tumor; TC: tumor core; WT: whole tumor; AVG:average; IS: Ischemic Stroke.}
\label{tab:medseg}
\resizebox{\textwidth}{!}{
\begin{tabular}{lllccccccccc}
\toprule
\textbf{Pretrain} & \textbf{Method} & \textbf{Flow Prior} & \multicolumn{4}{c}{\textbf{BraTS2023-PED}} & \multicolumn{4}{c}{\textbf{BraTS-Met}} & \textbf{ISLES} \\
\midrule
& & & ET & TC & WT & AVG & ET & TC & WT & AVG & IS\\
\midrule
\multirow{12}{*}{BrainMVP} & None (standard aug.) & -- & 54.86 & 85.95 & 87.82 & 76.21 & 70.89 & 75.99 & 74.71 & 73.86 & 82.59 \\
 & MixUp                & -- & 51.57 & 82.66 & 84.53 & 72.92 & 68.46 & 73.56 & 72.28 & 71.43 & 79.32 \\
 & TransMix             & -- & 52.94 & 84.06 & 85.78 & 74.26 & 69.73 & 74.85 & 73.59 & 72.72 & 80.64 \\
 & MergeMix             & -- & 53.84 & 84.93 & 86.62 & 75.13 & 70.32 & 75.43 & 74.21 & 73.32 & 81.21 \\
 & Elastic     & -- & 54.12 & 85.41 & 87.05 & 75.53 & 70.78 & 75.92 & 74.72 & 73.81 & 82.05 \\
 & SynthMorph       & -- & 54.58 & 85.89 & 87.58 & 76.02 & 71.24 & 76.41 & 75.18 & 74.28 & 83.02 \\
 & SDM-Aug              & -- & 55.02 & 86.31 & 88.12 & 76.48 & 71.73 & 76.93 & 75.67 & 74.78 & 83.76 \\
 & Raw Flow             & Farneb\"ack & 55.35 & 86.54 & 88.61 & 77.00 & 72.03 & 77.13 & 75.85 & 75.00 & 84.55 \\
 & Raw Flow             & RAFT & 56.40 & 87.49 & 89.36 & 77.75 & 74.53 & 79.63 & 78.35 & 77.50 & \underline{87.21} \\
 & Raw Flow             & GMA & \underline{56.65} & \underline{87.74} & \underline{89.61} & \underline{78.00} & \underline{74.86} & \underline{79.96} & \underline{78.68} & \underline{77.83} & 86.71 \\
 & \textbf{FlowWarp (Ours)} & \textbf{GMA} & \textbf{58.85} & \textbf{89.94} & \textbf{90.81} & \textbf{79.20} & \textbf{75.86} & \textbf{80.96} & \textbf{79.68} & \textbf{78.83} & \textbf{89.84} \\
 & MixUp + FlowWarp     & GMA & 50.19 & 81.28 & 83.15 & 71.54 & 66.03 & 71.13 & 69.85 & 69.00 & 80.60 \\
\midrule
\multirow{12}{*}{BrainDINO} & None (standard aug.) & -- & 56.02 & 86.97 & 88.94 & 77.31 & 72.18 & 77.29 & 76.01 & 75.16 & 84.96 \\
 & MixUp                & -- & 52.74 & 83.57 & 85.41 & 73.91 & 69.64 & 74.75 & 73.48 & 72.62 & 79.88 \\
 & TransMix             & -- & 54.17 & 85.02 & 86.78 & 75.32 & 71.03 & 76.11 & 74.98 & 74.04 & 81.36 \\
 & MergeMix             & -- & 55.06 & 85.86 & 87.64 & 76.19 & 71.61 & 76.70 & 75.42 & 74.58 & 81.93 \\
 & Elastic     & -- & 55.42 & 86.31 & 88.15 & 76.63 & 72.08 & 77.18 & 75.89 & 75.05 & 83.11 \\
 & SynthMorph       & -- & 55.91 & 86.79 & 88.62 & 77.11 & 72.59 & 77.69 & 76.42 & 75.57 & 84.18 \\
 & SDM-Aug              & -- & 56.38 & 87.25 & 89.10 & 77.58 & 73.15 & 78.24 & 76.96 & 76.12 & 85.32 \\
 & Raw Flow             & Farneb\"ack & 56.01 & 87.08 & 89.12 & 77.40 & 72.66 & 77.73 & 76.42 & 75.60 & 85.05 \\
 & Raw Flow             & RAFT & 57.14 & 88.14 & 89.97 & 78.42 & 74.18 & 79.21 & 77.86 & 77.08 & 87.02 \\
 & Raw Flow             & GMA & \underline{57.48} & \underline{88.46} & \underline{90.23} & \underline{78.72} & \underline{75.11} & \underline{80.05} & \underline{79.01} & \underline{78.06} & \underline{88.63} \\
 & \textbf{FlowWarp (Ours)} & \textbf{GMA} & \textbf{60.04} & \textbf{91.16} & \textbf{91.88} & \textbf{81.03} & \textbf{77.11} & \textbf{82.17} & \textbf{80.87} & \textbf{80.05} & \textbf{90.91} \\
 & MixUp + FlowWarp     & GMA & 51.66 & 82.61 & 84.37 & 72.88 & 67.51 & 72.64 & 71.26 & 70.47 & 80.88 \\
\bottomrule
\end{tabular}
}
\end{table*}

\begin{table*}[ht]
\centering
\caption{2D medical classification results. \textbf{Bold}: best. \underline{Underline}: second best. ACC: overall accuracy; AUC: area under the curve; BACC: average of recall values obtained on each class }
\label{tab:medcls}
\begin{tabular}{lllcccc}
\toprule
\textbf{Pretrain} & \textbf{Method} & \textbf{Flow Prior} & \multicolumn{2}{c}{\textbf{ChestX-ray14}} & \textbf{EyePACS} & \textbf{ISIC 2019} \\
\midrule
& & & AUC & ACC & ACC & BACC\\
\midrule
\multirow{9}{*}{BrainMVP} & None (standard aug.) & -- & 0.802 & 0.956 & 0.858 & 0.802 \\
 & MixUp                & -- & 0.784 & 0.942 & 0.831 & 0.776 \\
 & TransMix             & -- & 0.795 & 0.951 & 0.846 & 0.790 \\
 & MergeMix             & -- & 0.798 & 0.953 & 0.850 & 0.794 \\
 & Raw Flow             & Farneb\"{a}ck & 0.808 & 0.960 & 0.862 & 0.806 \\
 & Raw Flow             & RAFT & 0.816 & 0.966 & 0.876 & 0.828 \\
 & Raw Flow             & GMA & \underline{0.820} & \underline{0.968} & \underline{0.880} & \underline{0.836} \\
 & \textbf{FlowWarp (Ours)} & \textbf{GMA} & \textbf{0.826} & \textbf{0.972} & \textbf{0.888} & \textbf{0.852} \\
 & MixUp + FlowWarp     & GMA  & 0.798 & 0.952 & 0.850 & 0.794 \\
\midrule
\multirow{9}{*}{MedGemma} & None (standard aug.) & -- & 0.812 & 0.962 & 0.870 & 0.818 \\
 & MixUp                & -- & 0.793 & 0.947 & 0.842 & 0.787 \\
 & TransMix             & -- & 0.804 & 0.955 & 0.855 & 0.801 \\
 & MergeMix             & -- & 0.806 & 0.957 & 0.859 & 0.805 \\
 & Raw Flow             & Farneb\"{a}ck & 0.817 & 0.966 & 0.876 & 0.830 \\
 & Raw Flow             & RAFT & 0.822 & 0.969 & 0.883 & 0.842 \\
 & Raw Flow             & GMA & \underline{0.824} & \underline{0.970} & \underline{0.886} & \underline{0.848} \\
 & \textbf{FlowWarp (Ours)} & \textbf{GMA} & \textbf{0.834} & \textbf{0.978} & \textbf{0.898} & \textbf{0.865} \\
 & MixUp + FlowWarp     & GMA  & 0.804 & 0.956 & 0.857 & 0.807 \\
\bottomrule
\end{tabular}
\end{table*}

\subsection{Pairing and Flow Prior Construction}

The first step is to build a displacement prior with a dense correspondence model $G_\psi$. FlowWarp is agnostic to the estimator; we compare Farneb\"ack, RAFT, and GMA, using GMA by default.

For a 2D sample, we estimate
\begin{equation}
\mathbf{u}=G_\psi(\mathbf{x},\mathbf{x}').
\label{eq:2d_flow}
\end{equation}
The pairing operator $P$ draws $\mathbf{x}'$ from the training split. For static recognition tasks, it returns either a weakly transformed view of the same image or a semantically compatible same-class sample when labels are available. For multi-label settings such as ChestX-ray14, $P(\mathbf{x})$ selects samples sharing at least one positive label; the subsequent cycle-consistency filter attenuates mismatched regions, improving robustness to pairing noise without pixel mixing.

Full 3D optical flow is expensive and not consistently available across medical modalities. We therefore construct a pseudo-3D prior from slice-wise 2D correspondences with cross-slice regularization. For a volume $\mathbf{x}=\{\mathbf{x}_z\}_{z=1}^{D}$, the intra-entity prior uses adjacent slices:
\begin{equation}
\mathbf{u}^{\mathrm{intra}}_z=G_\psi(\mathbf{x}_z,\mathbf{x}_{z+1}),\qquad z=1,\ldots,D-1.
\label{eq:intra_flow}
\end{equation}
We then stack these in-plane fields and extend the last valid field to slice $D$, producing
\begin{equation}
\mathbf{U}^{\mathrm{intra}}(\mathbf{p},z)=\bigl(u_x(\mathbf{p},z),u_y(\mathbf{p},z),0\bigr).
\label{eq:intra_volume}
\end{equation}
The zero third component reflects a deliberate trade-off: regularize in-plane deformation while preserving inter-slice continuity through smoothing instead of estimating through-plane motion. In practice, intra-entity slice correspondence provides the main source of stable pseudo-3D supervision, while inter-entity pairing adds complementary diversity when anatomical alignment permits.

\paragraph{Inter-entity prior.}
When all volumes are resampled to a common orientation and resolution, FlowWarp can additionally use moderate cross-subject anatomical variation. Let $\mathbf{x}^a$ and $\mathbf{x}^b$ be two training volumes from the same dataset and modality, and optionally the same subtype when such metadata exists. We estimate
\begin{equation}
\mathbf{u}^{\mathrm{inter}}_z=G_\psi(\mathbf{x}^{a}_z,\mathbf{x}^{b}_z).
\label{eq:inter_flow}
\end{equation}
This branch is used only as a deformation prior; the paired volume never contributes intensities or labels. In practice, inter-entity pairing is restricted to consistently preprocessed datasets so that the resulting displacement remains conservative after scaling.

\paragraph{Reliability filtering.}
Raw correspondence fields often contain unstable vectors near occlusions, weak texture, or appearance mismatch. We therefore estimate forward and backward flows and compute the cycle residual
\begin{equation}
r(\mathbf{p})=\left\|\mathbf{u}_{a\rightarrow b}(\mathbf{p})+\mathbf{u}_{b\rightarrow a}\bigl(\mathbf{p}+\mathbf{u}_{a\rightarrow b}(\mathbf{p})\bigr)\right\|_2.
\label{eq:cycle_residual}
\end{equation}
The residual defines a soft reliability mask
\begin{equation}
w(\mathbf{p})=\min\left(1,\frac{\tau}{r(\mathbf{p})+\epsilon}\right),
\qquad
\hat{\mathbf{u}}(\mathbf{p})=w(\mathbf{p})\,\mathbf{u}(\mathbf{p}),
\label{eq:cycle_mask}
\end{equation}
which attenuates unreliable vectors instead of discarding them.

\subsection{Controlled Deformation Field}

The flow prior determines where to deform, but not how much. Since raw flow can produce negligible or unrealistic warps, we explicitly control deformation magnitude after correspondence estimation. We first normalize the filtered field using a per-sample robust scale:
\begin{equation}
\bar{\mathbf{u}}(\mathbf{p})=
\frac{\hat{\mathbf{u}}(\mathbf{p})}
{Q_{95}\bigl(\{\|\hat{\mathbf{u}}(\mathbf{q})\|_2:\mathbf{q}\in\Omega\}\bigr)+\epsilon},
\label{eq:robust_norm}
\end{equation}
where $\Omega$ is the spatial domain and $Q_{95}$ is the 95-th percentile of vector magnitudes.

We then smooth the normalized field with a Gaussian filter $S_\sigma$. For volumes, we use a separable 3D Gaussian that smooths both within slices and across adjacent slices to suppress staircase artifacts from slice-wise estimation. The final deformation field is obtained by multiplying the smoothed prior by a bounded random scale coefficient $s$:
\begin{equation}
\mathbf{u}_s(\mathbf{p})=
s\cdot d_{\max}\cdot S_\sigma(\bar{\mathbf{u}})(\mathbf{p}),
\qquad
s\sim\mathcal{D}_s,\quad \mathcal{D}_s\subseteq [0,1].
\label{eq:beta_control_revised}
\end{equation}
Here $d_{\max}$ is the maximum displacement budget. In implementation and ablations, we denote this displacement budget by \texttt{mag}, so $d_{\max}=\texttt{mag}$ in pixels. For both 2D inputs and 3D volumes, the same in-plane budget is used for the $(x,y)$ components, while the through-plane component remains zero. We require $\mathcal{D}_s$ to produce bounded, predominantly moderate scales; in our implementation, $\mathcal{D}_s=\BetaDist(\alpha,\beta)$ with default $\alpha=1$ and $\beta=3$. Unless otherwise specified, the default hyperparameters are $\texttt{mag}=15$, $\tau=1.0$ pixels, and Gaussian $\sigma=1.5$.

This magnitude controller keeps the augmentation stochastic yet conservative. Strict diffeomorphism is not formally enforced via a penalty term, which keeps throughput practical but leaves geometric regularity to be checked empirically. In our measurements, the combination of Gaussian smoothing and Beta-bounded magnitude limits folding rates ($\det J \le 0$) to below $0.1\%$. This supports low folding rates and stable local geometry under the evaluated settings, without constituting a formal guarantee for arbitrary deformations.

\subsection{Warping Strategy and Label Handling}

Given $\phi_s$, FlowWarp applies the same coordinate map to all spatially aligned tensors of the source sample. For a segmentation pair $(\mathbf{x},\mathbf{y})$,
\begin{equation}
\tilde{\mathbf{x}}=\mathbf{x}\circ\phi_s,\qquad
\tilde{\mathbf{y}}=\mathbf{y}\circ\phi_s.
\label{eq:label_warp}
\end{equation}
Images are resampled with bilinear interpolation in 2D and trilinear interpolation in 3D. Discrete labels use nearest-neighbor interpolation; equivalently, one may warp one-hot channels and apply $\arg\max$ afterward.

The label-preserving assumption is therefore controlled and conditional. It relies on semantically constrained pairing, reliability filtering, and conservative deformation magnitudes, and targets moderate label-compatible deformations instead of large warps that substantially alter semantic extent or induce folding.

\begin{figure*}[ht]
\centering
\includegraphics[width=0.78\textwidth]{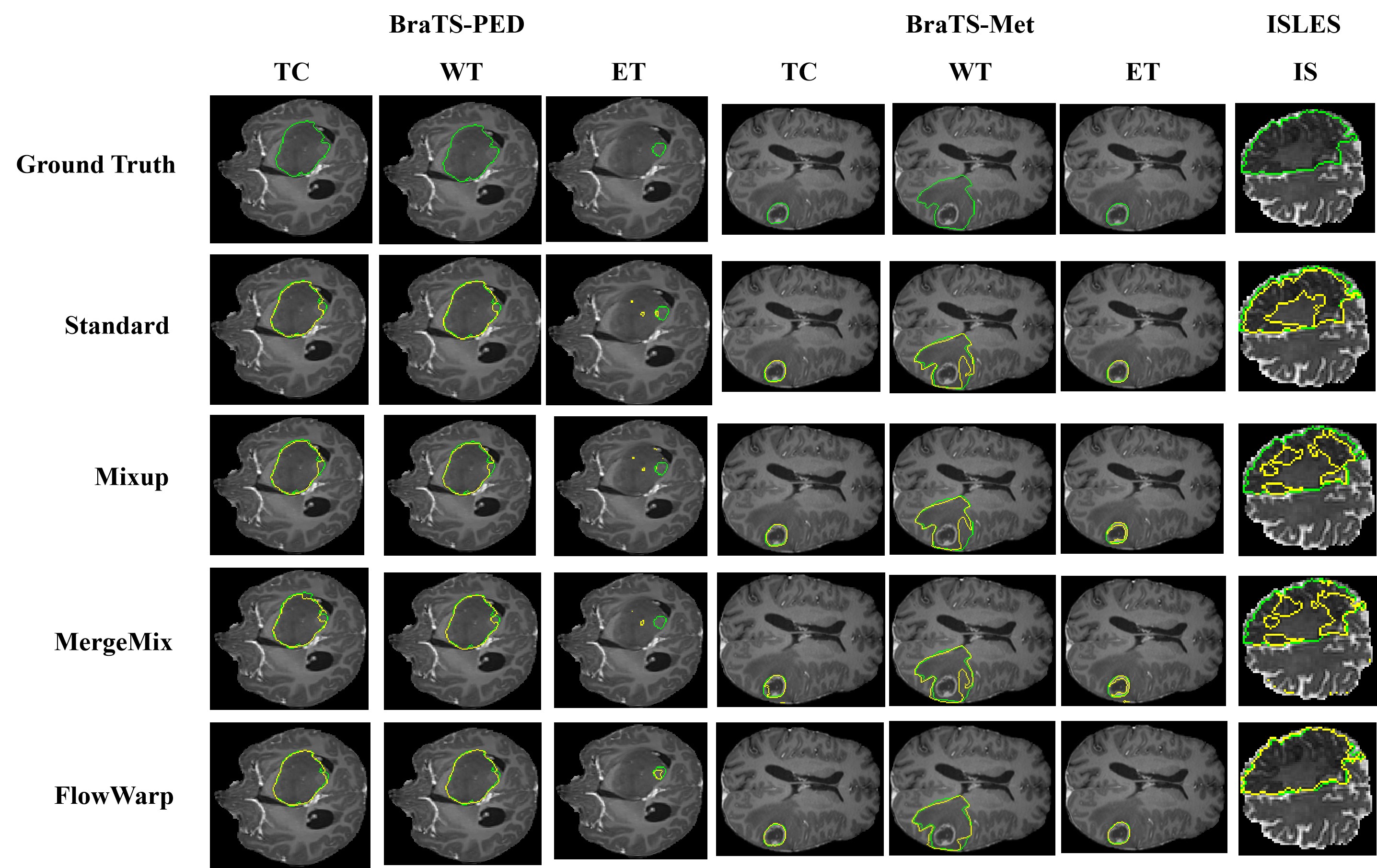}
\caption{
Qualitative comparison of augmentation strategies. FlowWarp deforms coordinates while preserving local structure in the shown medical and natural-image examples.
}
\label{fig:qualitative}
\end{figure*}

\section{Experiments}

Our experiments test whether FlowWarp improves medical segmentation and classification, whether the effect holds across datasets and flow priors, whether control improves on raw-flow warping, and where the evidence is bounded by cost, topology, and general-domain scope.

\subsection{Experimental Setup}
\paragraph{Datasets.}

We evaluate 3D medical segmentation on BraTS-Ped (99 cases), BraTS-Met (238 cases), and ISLES 2022 (238 cases), and 2D medical classification on ChestX-ray14 (112,120 X-rays), EyePACS (35,126 fundus images), and ISIC 2019 (25,331 skin-lesion images), reporting Dice, AUC, accuracy, and balanced accuracy as appropriate. We also include a small ImageNet-1K case study with DeiT-S.

\paragraph{Implementation details.}
The medical experiments use the pretrained representations in Tables~\ref{tab:medseg} and~\ref{tab:medcls}; the general-domain case study uses DeiT-S. We train with AdamW and a cosine schedule on four NVIDIA H100 GPUs. Unless otherwise specified, FlowWarp uses $\alpha{=}1$, $\beta{=}3$, \texttt{mag}=15, and $\tau{=}1.0$. Results are averaged over three runs, with variance within $\pm 0.3\%$. Online GMA adds about $20\%$ training time, while deterministic pairing enables offline caching. Mixing baselines are tuned over $\alpha \in \{0.2, 0.4, 1.0, 4.0\}$ when applicable.

\paragraph{Compared methods.}
We compare standard augmentation, MixUp~\cite{mixup}, TransMix~\cite{transmix}, MergeMix~\cite{mergemix}, and raw flow warping with Farneb{\"a}ck, RAFT, and GMA under the same displacement budget. For 3D segmentation, we additionally include deformation-specific baselines, namely Elastic~\cite{simard2003best}, SynthMorph~\cite{hoffmann2022synthmorph}, and SDM-Aug~\cite{he2024statistical}. ``Raw Flow'' denotes unregularized flow baselines, while ``\textbf{FlowWarp (Ours)}'' uses GMA with the full Beta-modulated controller.

\subsection{Main Results on Medical Tasks}

\subsubsection{Medical Segmentation}

Table~\ref{tab:medseg} tests whether correspondence-guided deformation improves structure-sensitive segmentation. Classical Elastic improves over mixing-based baselines, and the registration-driven or statistical deformation baselines (SynthMorph, SDM-Aug) provide further gains, but FlowWarp remains strongest across both pretraining settings. Raw-flow baselines improve from Farneb\"ack to RAFT to GMA, and FlowWarp further improves on GMA with the full controlled-warping pipeline.

With BrainMVP pretraining, FlowWarp reaches 79.20\% average Dice on BraTS-Ped, 78.83\% on BraTS-Met, and 89.84\% on ISLES, gaining +2.99, +4.97, and +7.25 Dice over standard augmentation. The deformation-specific baselines follow a clear progression, with Elastic at 75.53/73.81/82.05, SynthMorph at 76.02/74.28/83.02, and SDM-Aug at 76.48/74.78/83.76 on these three benchmarks, which confirms that more structured deformation modeling helps but still remains below correspondence-guided controlled warping. With BrainDINO, FlowWarp reaches 81.03\%, 80.05\%, and 90.91\%, while the best competing deformation baseline, SDM-Aug, reaches 77.58\%, 76.12\%, and 85.32\%. The BraTS-Ped enhancing-tumor Dice changes from 54.86\% to 58.85\%, which suggests better preservation of small irregular regions. The consistent Elastic \textless SynthMorph \textless SDM-Aug \textless Raw Flow GMA \textless FlowWarp pattern indicates that better deformation priors help, but controlled deformation remains necessary.

\subsubsection{Medical Classification}

Table~\ref{tab:medcls} tests transfer to medical classification. With BrainMVP, FlowWarp reaches 0.826 AUC and 0.972 accuracy on ChestX-ray14, 0.888 accuracy on EyePACS, and 0.852 balanced accuracy on ISIC 2019. With MedGemma, FlowWarp reaches 0.834, 0.978, 0.898, and 0.865. The Farneb\"ack \textless RAFT \textless GMA \textless FlowWarp ordering supports the complementarity of correspondence quality and deformation control. MixUp-family baselines remain weaker across all three datasets, which is consistent with the risk that direct mixing can corrupt subtle disease cues even under stronger masking policies.

\begin{table}[ht]
\centering
\caption{ImageNet-1K case study with DeiT-S. Top-1 is clean accuracy; mCE is lower better; Geo. Robust averages geometric stress tests.}
\label{imagenet}
\resizebox{\linewidth}{!}{
\begin{tabular}{l l ccc}
\toprule
\textbf{Method} &
\textbf{Flow Prior} &
\textbf{Top-1} &
\textbf{mCE}$\downarrow$ &
\textbf{Geo. Robust} \\
\midrule
None (standard aug.) & -- & 76.4 & 58.9 & 61.7 \\
MixUp & -- & 77.9 & 55.2 & 62.8 \\
TransMix & -- & 78.1 & 54.8 & 63.3 \\
MergeMix & -- & 78.4 & 54.1 & 63.8 \\
Raw Flow & Farneb\"ack & 78.1 & 54.3 & 63.9 \\
Raw Flow & RAFT & 78.7 & 53.0 & 64.8 \\
Raw Flow & GMA & \underline{78.9} & \underline{52.4} & \underline{65.4} \\
\textbf{FlowWarp (Ours)} & \textbf{GMA} & \textbf{79.6} & \textbf{51.2} & \textbf{66.8} \\
MixUp + FlowWarp & GMA & 76.8 & 56.8 & 61.9 \\
\bottomrule
\end{tabular}}
\end{table}

\subsection{Small General-Domain Case Study}
\label{ssec:main_general}

Table~\ref{imagenet} gives a lightweight ImageNet-1K case study. FlowWarp improves Top-1 from 76.4\% to 79.6\%, reduces mCE from 58.9 to 51.2, and raises geometric robustness from 61.7\% to 66.8\%. The same ordering observed on the medical benchmarks is preserved here, with stronger correspondence improving the raw-flow baselines and the full controller giving the strongest result. This small study suggests that the mechanism is not purely medical-domain specific, while the main experimental emphasis still remains on medical augmentation.

\subsection{Qualitative Results}

Figure~\ref{fig:qualitative} shows that MixUp and CutMix can introduce ambiguity or blurred structures, while FlowWarp produces smoother coordinate-domain deformations in the shown examples. This visual trend is especially clear on the medical example, where boundary corruption is more consequential. The qualitative comparison is consistent with the quantitative gains reported in Tables~\ref{tab:medseg}--\ref{imagenet}.

\subsection{Confidence and Geometry Consistency}

\begin{figure}[t]
\centering
\includegraphics[width=\linewidth]{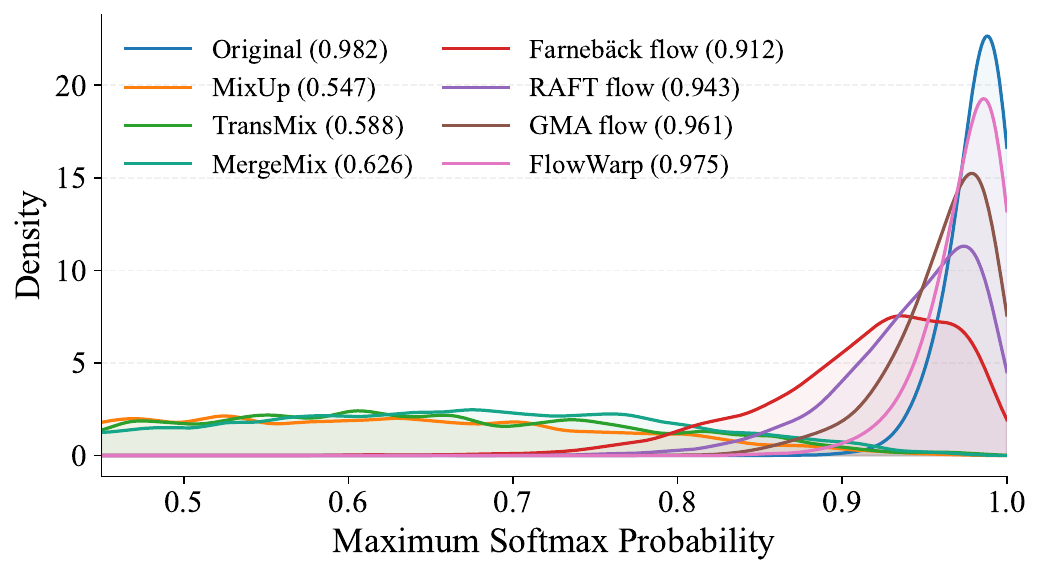}
\caption{Maximum-softmax distributions under augmentation. Concentration near 1 indicates better confidence preservation under controlled warping.}
\label{fig:manifold}
\end{figure}

We use maximum softmax probability on augmented validation images as a lightweight proxy for confidence preservation, not a formal proof that samples remain on the data manifold or that the warp stays diffeomorphic. Figure~\ref{fig:manifold} shows that MixUp and CutMix shift confidence lower, while flow-based methods remain closer to original images; the pattern improves from Farneb\"ack to RAFT to GMA, with FlowWarp closest to the unaugmented reference. This supports the view that controlled geometric deformation better respects semantic identity than direct intensity mixing in the tested settings.

\subsection{Ablation Studies}
\label{sec:ablation}

We ablate the controller components that determine deformation magnitude: Beta-shape selection and warp strength. The effect of flow prior and full control is visible in the main tables, where performance improves from Farneb\"ack to RAFT to GMA and reaches the best result with FlowWarp in the reported settings. We therefore focus the dedicated ablations below on the two variables that most directly govern deformation strength in practice.

\subsubsection{Effect of Beta Distribution Shape}

FlowWarp samples the deformation scale from a Beta distribution. We grid search $\alpha,\beta$ while keeping other training settings unchanged to test how sensitive the method is to different bounded strength distributions.

\begin{table}[ht]
\centering
\caption{Beta-parameter diagnostic on BraTS-Met (average Dice, \%).}
\label{tab:method_beta}
\resizebox{\linewidth}{!}{
\begin{tabular}{lcccccc}
\toprule
$\boldsymbol{\alpha\backslash\beta}$ & \textbf{0.5} & \textbf{1.0} & \textbf{2.0} & \textbf{3.0} & \textbf{4.0} & \textbf{5.0}\\
\midrule
0.5 & 78.60 & 72.84 & 76.99 & 78.61 & 75.76 & 76.14 \\
1.0 & 78.77 & 72.96 & 77.00 & \textbf{78.83} & 75.77 & 76.15 \\
1.5 & 78.42 & 72.95 & 76.96 & 78.47 & 75.75 & 76.12 \\
3.0 & 76.94 & 72.66 & 75.73 & 76.94 & 74.41 & 74.85 \\
4.0 & 76.35 & 72.46 & 75.44 & 76.35 & 73.95 & 74.43 \\
5.0 & 75.11 & 71.88 & 74.68 & 75.11 & 73.11 & 73.97 \\
\bottomrule
\end{tabular}
}
\end{table}

Table~\ref{tab:method_beta} peaks at $(\alpha,\beta)=(1,3)$ with 78.83\% Dice. Neighboring settings $(0.5,3)$ and $(1.5,3)$ remain competitive, while larger parameters or $\beta$ near 1.0 weaken performance. This suggests that the controller works best in a moderate asymmetric regime that favors mild deformations while still allowing occasional stronger samples.

\subsubsection{Effect of Warp Strength}

The parameter \texttt{mag} controls the maximum deformation amplitude, so we test sensitivity across several values to identify the most effective displacement budget in practice.

\begin{table}[ht]
\centering
\caption{Warp-strength diagnostic. Dice is reported for BraTS-Met and ISLES, accuracy for EyePACS.}
\label{tab:method_mag}
\begin{tabular}{lccc}
\toprule
\textbf{mag} & \textbf{BraTS-Met} & \textbf{ISLES} & \textbf{EyePACS} \\
\midrule
5 & 77.92 & 88.72 & 87.94 \\
10 & 76.84 & 89.18 & 88.21 \\
15 & \textbf{78.83} & \textbf{89.84} & \textbf{88.80} \\
20 & \underline{78.41} & \underline{89.53} & 88.58 \\
25 & 77.98 & 88.96 & \underline{88.67} \\
\bottomrule
\end{tabular}
\end{table}

Table~\ref{tab:method_mag} favors a moderate regime: \texttt{mag}=15 is best on all three datasets. Smaller values underuse the correspondence prior, whereas larger values remain competitive but weaker in the evaluated budget range. The same preference across segmentation and classification supports the choice of a conservative default strength.

\subsection{Scope, Cost, and Limitations}

FlowWarp depends on semantically compatible pairings and reliable correspondence; poor anatomical, modality, or class alignment can weaken label compatibility. Cycle filtering and conservative magnitude control reduce but do not remove this risk. The pseudo-3D prior regularizes in-plane deformation but does not estimate through-plane motion. Our expanded segmentation comparisons now include Elastic, SynthMorph, and SDM-Aug, but broader sweeps over additional registration and deformation-model variants remain open. Online GMA adds about $20\%$ training time unless cached, and the ImageNet-1K result remains a case study. For medical data, FlowWarp is a training-time augmentation method, not a substitute for deployment-time safety evaluation.

\section{Conclusion}
We studied controlled non-rigid augmentation for structure-sensitive visual recognition. FlowWarp uses dense correspondence as a deformation prior while keeping paired intensities and labels untouched. Across the evaluated medical settings, filtered, Beta-bounded flow warping improves over standard augmentation, mixing-based baselines, classical elastic deformation, registration-driven augmentation, statistical deformation modeling, and raw-flow warping. Future work should address broader validation, uncertainty analysis, and full 3D deformation priors where through-plane motion is load-bearing.

\appendix
\nocite{*}
\bibliography{aaai2027}

\end{document}